# Residual Actuator-Target Reinforcement Learning for Flapping-wing Vehicle

Haichuan Li
haichuan.li@evenrobot.com
https://haichuan.evenrobot.com/blog/rlforflapping-wing/

***Abstract*—Flexible forward flight of a finless bird-scale flapping-wing vehicle is a hard control problem: the open-loop gait trims at a single nose-down attitude, pitch and yaw are statically unstable, yaw can only be produced by asymmetric wing motion, and every actuator is a periodic servo whose effect depends on when within the stroke it acts. We propose *residual actuator-target reinforcement learning*, a joint-level controller: a policy running at 50 Hz adds bounded corrections directly to the servo targets (flap and twist of each wing, elevator) of a 5 Hz open-loop gait. The gait carries the knowledge of how to produce lift and thrust. The joint-level residual gives the policy authority *within* a single stroke to trim, stabilize and steer, which gait-parameter interfaces such as central pattern generators (CPGs) lack, while the gait prior avoids the unreliable learning of full joint targets. We analyze control in *stroke phase*. A frequency-domain measure of within-stroke bandwidth explains the expressiveness of joint-level commands. Actuation delay, their main weakness, acts as a phase shift of $36^\circ$ per control step. We counter it with a delay-aware formulation: issued-action observation, a phase-rate channel that retimes the stroke, and delay and servo-rate randomization. A virtual wind tunnel grounds the design by identifying the unstable modes and the dominant wing channels. We pose three falsifiable hypotheses (learned stabilization, bandwidth-limited accuracy, delay-robust joint-level control) and test them against an open-loop gait, a tuned cascaded PID controller, CPG and direct joint-target interfaces, and sampling-based model predictive control. Preliminary simulation results show stabilized tracking in crosswind and gusts, where the gait alone climbs out within 2.3 s and the PID controller never completes an episode. Joint-level residuals are the most accurate interface under steady crosswind, and delay-aware joint-level policies with a phase-rate channel stay successful under 20 ms and 40 ms delay.**

## I. Introduction

Bird-scale ornithopters now fly outdoors and perch autonomously [7, 17]. Their flight controllers, however, still act on the stroke only coarsely: tail surfaces provide stability, and the wings follow open-loop or slowly modulated schedules [7]. Birds control flight through continuous adjustment of the wing stroke itself [12], and a robot bird without a rudder has been flown by morphing its wings and tail [4]. Exploiting the full authority of flapping wings requires a controller that commands the wing joints directly, within each stroke. We address this on a finless forward-flight vehicle with a flap servo and a twist servo per wing and an elevator (Fig. 1). Three properties make joint-level control hard. *First*, the vehicle cannot fly open loop: its gait balances forces only at one attitude and speed, and without feedback it pitches up and leaves the admissible altitude band within 2.3 s. *Second*, the actuators are periodic: each servo command changes lift, thrust, roll, pitch and yaw at once, and its effect depends on *when* within the stroke it is applied. *Third*, yaw can only be produced by asymmetric wing motion, which couples strongly into roll. A cascaded PID controller tuned by evolution strategies on the same channels never completes a test episode.

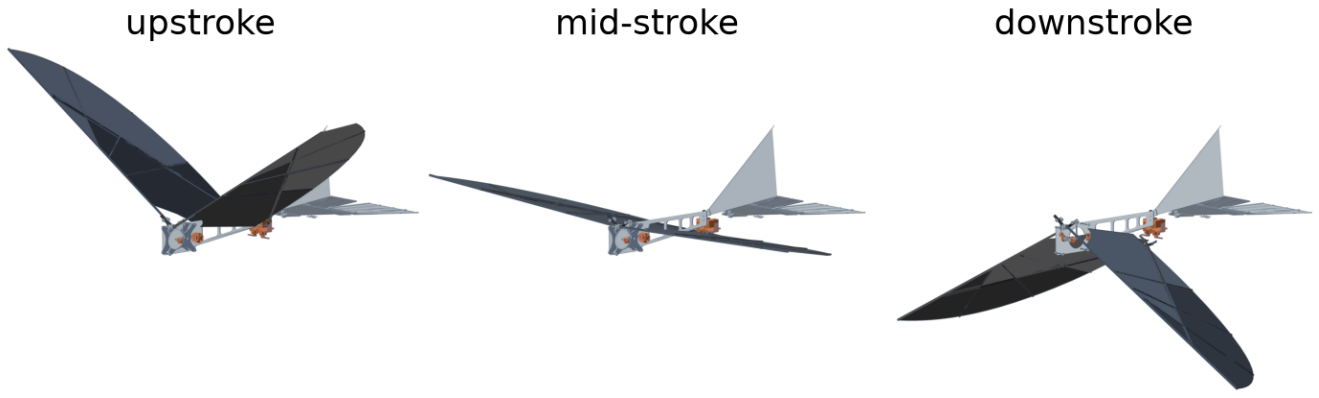

Fig. 1. The bird-scale flapping-wing robot at three phases of its stroke. Each wing has a flap and a twist actuator; the horizontal tail carries an elevator.

**Key idea.** We keep what a gait does well (producing lift and thrust with a fixed, efficient stroke), and let reinforcement learning (RL) correct the joint targets of that gait at every control step [10, 14]. The policy's output is the servo command itself. Compared with learning the parameters of a central pattern generator (CPG) [2], joint-level residuals reshape a single stroke, for instance twisting one wing more during half of the downstroke to produce a yaw moment. Compared with learning full joint targets from scratch [3], the gait prior makes learning reliable. Because a stroke spans only ten control steps, two properties of the interface govern performance: how much of a stroke the policy can reshape, which sets accuracy, and the stroke phase at which its commands arrive, which sets robustness. Joint-level residuals maximize the first; we design the second. Our contributions are:

1) Residual actuator-target RL for forward flapping flight: joint-level residuals on a periodic gait, grounded in a virtual wind-tunnel analysis of trim, stability and control authority that identifies the unstable modes and the wing channels the policy must use.
2) A stroke-phase analysis of joint-level control: a frequency-domain measure of within-stroke bandwidth that quantifies why joint-level residuals are more expressive than CPG interfaces, and the identification of actuation delay as a stroke-phase shift per control step.
3) Delay-aware joint-level control: issued-action observation, which restores the Markov property of the delayed system, a phase-rate channel that retimes the stroke, and servo/delay randomization.

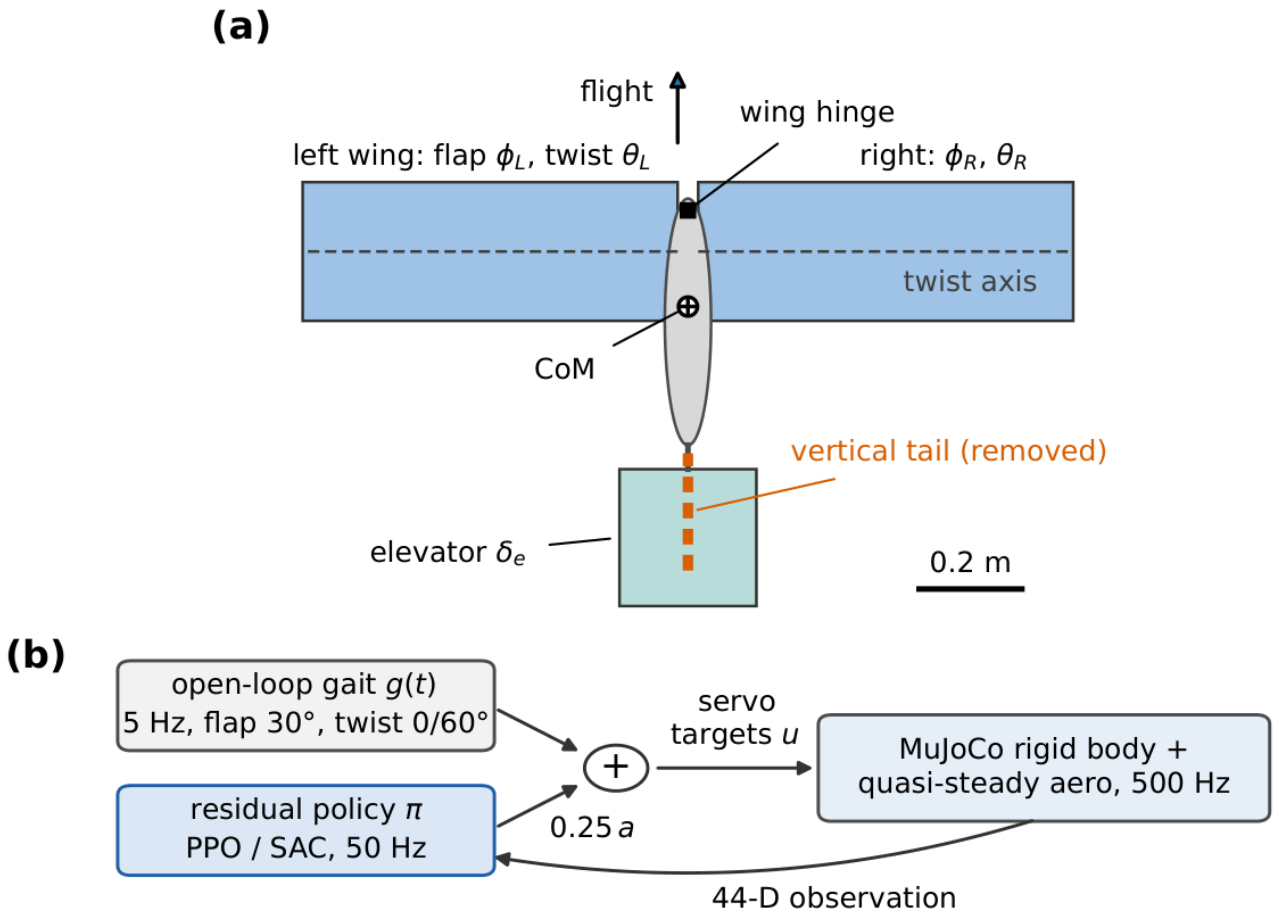

Fig. 2. (a) Simulated planform: flap (body roll axis) and twist (spanwise axis) per wing; the elevator is the only tail control; the vertical tail (dashed) is restored only for an ablation. (b) Residual actuator-target control loop.

4) Hypotheses and protocol with baselines from open loop and PID to CPG, direct joint targets and model predictive control, with preliminary evidence (Secs. V–VI).

## II. Related Work

**Tailless and bird-scale flappers.** Insect-scale flappers fly without tail surfaces by stroke modulation or wing-root twist, but in hover and under hand-designed control. Bird-scale ornithopters fly forward with tail surfaces [7, 17]; SmartBird twists its wings on an open-loop schedule, and model predictive contouring control tracks trajectories accurately on a tailed ornithopter. PigeonBot II flies without a rudder by reflexive wing and tail morphing [4]. Our vehicle has neither a fin nor morphing surfaces: yaw must come from the flapping stroke itself.

**Learning flapping flight.** RL has produced aggressive maneuvers of a hummingbird robot on top of a model-based stabilizer [6] and flight control from wing-strain sensing. Closest to our setting, Cai et al. [3] learn full-range joint targets of a bird-inspired flapper with a curriculum. We instead learn bounded residuals on a gait, remove the fin, and test the choice of interface against alternatives under delay, and perturbations.

**Structured action spaces.** Residual RL refines a nominal controller [10, 14]; policies modulating trajectory generators [9] or CPG parameters [2] are the legged-robot analogue of learning on a gait. In legged locomotion a gait cycle spans tens of control steps; in our vehicle a stroke spans only ten, which makes the within-stroke bandwidth and timing of an interface first-order design variables rather than implementation details.

## III. Problem and Flight Physics

**Vehicle model.** The robot is a rigid body with state $x = (p, v, q, \omega)$ (position, velocity, attitude quaternion, body rates), two plate wings ($0.18\,\mathrm{m}^2$ each, semi-span 0.75 m) and a horizontal tail with elevator (Fig. 2a). It is authored in Unity, exported with a content hash, and integrated in MuJoCo [15] at 500 Hz. The five servo angles $\theta = (\phi_L, \phi_R, \vartheta_L, \vartheta_R, \delta_e)$ (flap, twist, elevator) move toward their targets $u$ at a bounded rate (sim step $\delta t$),

$$\theta_{i,n+1} = \theta_{i,n} + \mathrm{clip}\big(u_i - \theta_{i,n},\, -\dot{\theta}_i^{\max}\delta t,\, \dot{\theta}_i^{\max}\delta t\big), \tag{1}$$

with design limits $\dot{\theta}^{\max} = 12000$ (flap) and $16\,000\,°/\mathrm{s}$ (twist). Each surface $j$ produces quasi-steady flat-plate forces $C_L = A_1 \sin 2\alpha_j$, $C_D = C_{D,0} + A_2(1 - \cos 2\alpha_j)$ [5] at the local airspeed $v_j = v + \omega \times r_j + \dot{r}_j - w$, which includes flapping and twisting motion $\dot{r}_j$ and the wind $w$.

**Task.** The robot must track a 3D reference $p^\star(t)$ that consists of a launch ramp, a 0.5 m to 1.5 m climb and cruise at 2.5 m/s to 4 m/s along a line, a lateral sine or a left/right arc, starting from a perturbed state at 6 m altitude, under an unknown wind $w(t)$. An episode fails if the robot leaves the band from 1.5 m altitude to 5 m above its start. We cast control as a partially observed MDP with period $\Delta t = 20\,\mathrm{ms}$ and horizon 10 s.

**Virtual wind tunnel.** To understand what the controller must do, we hold the body at fixed attitude and airspeed while the wings run the gait and average the aerodynamic wrench over four strokes after two warm-up strokes, yielding cycle-averaged forces $\bar{F}(V, \theta_b, \beta)$ and moments $\bar{M}(V, \theta_b, \beta)$ over speed $V$, body pitch $\theta_b$ and sideslip $\beta$. Perturbing one actuator channel at a time gives the cycle-averaged control derivatives. Three findings shape the problem. *Trim:* vertical force equals weight and thrust equals drag only at 4.1 m/s with the body pitched 20° nose-down; the gait leaves a −0.38 N m pitch moment. *Instability:* both $\partial \bar{M}_y/\partial \theta_b \approx 0.018\,\mathrm{N\,m}/°$ and $\partial \bar{M}_z/\partial \beta = 23\,\mathrm{mN\,m}/°$ (at 3 m/s) are positive, so pitch and yaw diverge. *Authority:* at full residual, differential twist produces 1.70 N m of yaw—44 times the rudder's 0.039 N m—but also 1.75 N m of roll; differential flap acts mainly on roll (0.23 N m); symmetric twist changes pitch moment by $+0.44/{-0.19}\,\mathrm{N\,m}$, five times the elevator. The original fin lowers the yaw divergence $\partial \bar{M}_z/\partial \beta$ by only 15 % and adds at most 4 % to yaw damping. Hence the fin contributes little stability and almost no control; what replaces it is coupled, phase-dependent control, which is what the policy must learn.

## IV. Residual Actuator-Target Learning

### *A. Gait prior and residual*

The gait is a function of stroke phase $\varphi$. Both wings flap sinusoidally and switch twist between a downstroke and an upstroke value,

$$g_\phi(\varphi) = A_0 \sin \varphi, \qquad g_\vartheta(\varphi) = \begin{cases} \vartheta_d, & \cos(\varphi + \psi) \geq 0 \\ \vartheta_u, & \text{otherwise} \end{cases} \tag{2}$$

with $A_0 = 30°$, $\vartheta_d = 0°$, $\vartheta_u = 60°$, lead $\psi = 45°$, and the elevator neutral. On the clock, $\varphi = 2\pi f_0 t$ with $f_0 = 5\,\mathrm{Hz}$, so one stroke spans $N = 1/(f_0 \Delta t) = 10$ control steps. The policy $\pi(a \mid o)$ outputs $a \in [-1, 1]^5$ and the servo targets are

$$u_k = \mathrm{clip}\big(g(\varphi_k) + \rho \odot a_k,\, u^{\min}, u^{\max}\big), \tag{3}$$

with $\rho$ equal to $\pm 15^\circ$ in flap and twist and $\pm 7.5^\circ$ in elevator. Three properties motivate Eq. (3). (i) At $a = 0$ the robot executes the gait, so exploration starts from a lift-producing stroke rather than from a falling robot. (ii) The residual is bounded, so the policy cannot unlearn the gait; $\rho$ trades reliability against authority (at $\pm 6^\circ$ the policy cannot stay aloft; at $\pm 30^\circ$ it flies but learns more slowly). (iii) $a$ is applied every step and independently per wing, so the policy can impose ten different asymmetric corrections within one stroke (Fig. 5), e.g., differential twist only during the downstroke, where it generates yaw.

## *B. A stroke-phase view of action interfaces*

Interfaces differ in how a policy decision at step $k$ propagates into the servo targets. Let $h$ be the impulse response from the policy output to the targets (for a parameter interface, of the amplitude or bias it controls). We define the *within-stroke bandwidth* of an interface as its gain at the stroke frequency $\omega_s = 2\pi f_0$,

$$B = \left|H(e^{j\omega_s \Delta t})\right|, \qquad H_\tau(z) = \frac{\kappa}{1 - (1 - \kappa)z^{-1}}, \quad \kappa = \frac{\Delta t}{\tau + \Delta t} \tag{4}$$

where $H_\tau$ is the first-order parameter filter of a CPG interface. A residual has $B = 0.98$ (only the zero-order hold), a CPG with $\tau = 0.02\,\mathrm{s}$ has $B = 0.75$, with $\tau = 0.1\,\mathrm{s}$ (half a stroke) $B = 0.28$, and a stroke-latched CPG, which resamples its parameters once per stroke, has $B = 0$ (Fig. 3). $B$ measures how much of a stroke the policy can reshape; it does not depend on the command is called a residual or a parameter.

The same view explains timing. A delay of $d$ control steps between decision and actuation rotates every correction by

$$\Delta\varphi = \omega_s\, d\, \Delta t = d \cdot 36^\circ. \tag{5}$$

Because the cycle-averaged effect of a correction depends on its phase—the yaw moment of differential twist, for instance, depends on whether it acts on the downstroke or near reversal—a delay of one or two steps can weaken or even reverse the intended moment. Interfaces with low $B$ are insensitive to $\Delta\varphi$ because they cannot place corrections in phase in the first place; the residual is the most sensitive. Accuracy and timing robustness are therefore expected to trade off along $B$, which is the core of **H3–H4**.

## *C. Delay-aware formulation*

With an actuation delay of $d$ steps the applied command is $a_{k-d}$, and the system is Markov only in the augmented state $(x_k, a_{k-d}, \ldots, a_{k-1})$. We therefore include the last *issued* residual $a_{k-1}$ in the observation $o_k$; together with the servo positions and velocities, which reveal the commands already applied, the recent observations then expose the commands still in flight. Observing the *applied* command instead hides the delay from the policy: our audit found that this choice, used in an earlier version of the pipeline, made delay-randomized clock residuals appear to fail at 20 ms (Sec. VI). During training, each episode draws a delay $d \sim \mathcal{U}\{0, 1, 2\}$ and scales both servo rate limits of Eq. (1) by $s$ with $\log s \sim \mathcal{U}[\log 0.1, \log 1]$, so that the policy learns corrections that remain effective when they arrive late or are executed slowly.

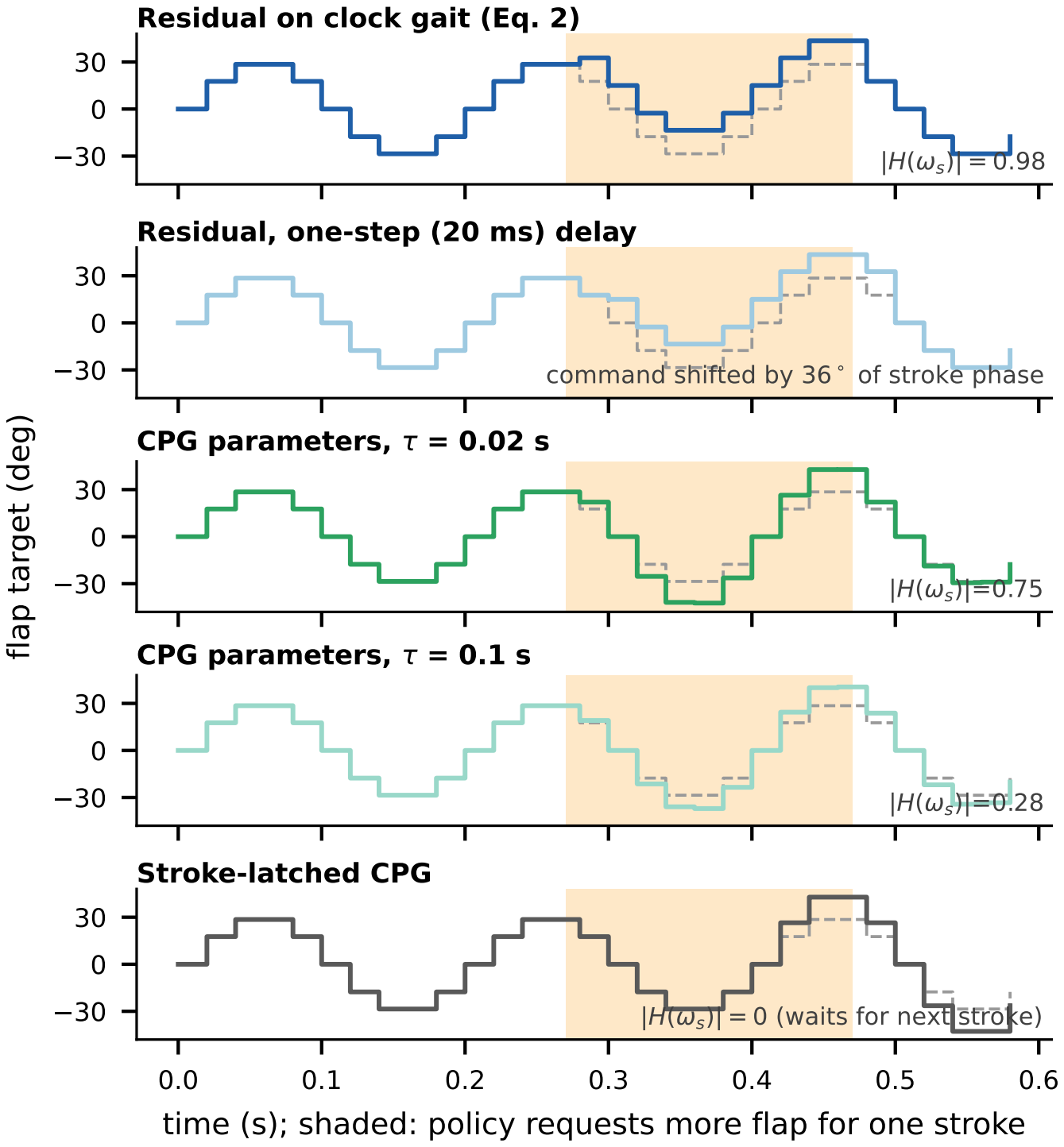

Fig. 3. How a single policy decision reaches the flap servo under each interface (computed with the gait of Eq. (2); dashed: gait). The policy requests more flap for one stroke (shaded). The residual acts at the next control step; a one-step delay shifts it by $36^\circ$ of stroke phase (Eq. (5)); CPG parameter filters attenuate within-stroke changes according to their bandwidth $B$ (Eq. (4)); a stroke-latched CPG waits for the next stroke.

## *D. Observation, reward and randomization*

The 44-D observation $o_k$ contains the gravity direction and angular and linear velocity in the body frame; position and velocity errors to $p^\star$ in the heading frame; heading and yaw-rate errors; the error to a preview point 0.4 s to 0.8 s ahead; servo positions and velocities; the issued residual $a_{k-1}$; and $(\sin\varphi_k, \cos\varphi_k)$. The wind is never observed. The reward is

$$r_k = \sum_j w_j \exp\left(-\|e_{j,k}\|^2/\sigma_j^2\right) + w_p\, \Delta_k - \sum_m c_m\, \ell_{m,k}, \tag{6}$$

with Gaussian kernels on along-track, lateral and vertical position error, velocity, heading, yaw rate and preview error; a progress term $\Delta_k$ that rewards a decrease of the absolute along-track error; and penalties $\ell_m$ on attitude excursions, body rates, lateral and vertical velocity, backward motion, action rate and smoothness, left–right asymmetry and joint limits, with a terminal penalty on failure. Each training episode draws a constant horizontal wind of up to 1 m/s in a random direction, with probability 0.5 up to two gusts of up to 1.5 m/s for 0.3 s to 1 s, and perturbs the start by $\pm 0.1\,\mathrm{m}$, $\pm 5^\circ$, $\pm 0.3\,\mathrm{m/s}$ and $\pm 0.5\,\mathrm{rad/s}$.

### *E. Learning*

We train with PPO [13, 11] (two 256-unit tanh layers for policy and value, six parallel environments, 512-step rollouts, minibatches of 256, learning rate $3 \times 10^{-4}$, $\gamma = 0.99$, GAE $\lambda = 0.95$, clip 0.2, running normalization of observations and rewards) for 1.5 M environment steps. For **H1** we repeat training with SAC [8]. Checkpoints are selected on a validation set disjoint from the test references.

### *F. Interface family*

To test **H3–H4** we change *only* how $a$ reaches the servos, keeping observation, reward, randomization and budget fixed: (i) the *residual* of Eq. (3); (ii) a *frequency residual* that adds a phase-rate channel, $\varphi_{k+1} = \varphi_k + \omega_s(1 + 0.4\, a_\omega)\Delta t$ (3 Hz to 7 Hz), so the policy can retime the stroke; (iii) *filtered CPG parameters* [2], where $a$ sets flap amplitude $A_0(1 + 0.5\, \bar{a})$, per-wing twist bias $\pm 15^\circ$ and frequency through $H_\tau$ with $\tau \in \{0.02, 0.05, 0.1\}$ s; (iv) a *stroke-latched CPG* ($B = 0$); and (v) *direct targets* [3] without a gait.

## V. Hypotheses and Experimental Protocol

**H1** *Learned stabilization.* The residual policy tracks the references in calm air, gusts and $\pm 1\,\mathrm{m/s}$ crosswind with success $\geq 0.95$ and IQM 3D error $\leq 0.5$ m, where the open-loop gait and a tuned cascaded PID controller on the same channels fail. *Rejected* if either threshold is missed by PPO or SAC at equal budget.

**H2** *The fin is dispensable.* Restoring fin and rudder does not improve success or IQM error by more than 20 % under any condition. *If rejected* although the fin changes static stability and damping by only 4 % to 15 %, the fin's value lies in disturbance response or learnability, not in stability.

**H3** *Bandwidth sets accuracy.* Tracking error decreases monotonically with $B$: stroke-latched $>$ CPG ($\tau = 0.1$ s) $>$ CPG ($\tau = 0.02$ s) $\approx$ residual. *Rejected* if a low-$B$ interface matches the residual, or if the fast CPG remains as inaccurate as the slow one, which would point to the parameterization rather than bandwidth.

**H4** *Phase sets robustness.* Without delay in training, delay of one step breaks high-$B$ interfaces. With issued-action observation and delay/servo randomization, success is maintained up to 60 ms delay and $0.08\times$ servo rate; the accuracy cost of this randomization is smaller for interfaces that can absorb a phase shift (fast CPG, frequency residual) than for the clock-driven residual.

**Evaluation.** Six references (lines at 2.5/3/4 m/s, a 1.5 m lateral sine, 20 m arcs) are flown from ten perturbed starts each under calm air, $\pm 1$ and 1.5 m/s crosswind (the latter outside training) and a 1.5 m/s, 0.5 s lateral gust. Stress tests apply policy-side delay (the gait runs on time, the residual is late) or actuator-side delay (the whole target is late) of 20–60 ms, servo rate limits scaled by 0.25–0.05, and model errors in mass ($\times 0.8$, $\times 1.2$), lift ($\times 0.8$, $\times 1.2$), drag ($\times 1.5$) and center of mass ($\pm 2$ cm). Success means surviving the episode with 3D RMS error below 1 m; accuracy is the interquartile mean (IQM) of the 3D RMS of successful episodes with stratified-bootstrap intervals [1]. Interfaces are compared at the seed level (Welch tests on per-seed values and equivalence within 25 %).

**Baselines.** *Open-loop gait* ($a \equiv 0$). *Cascaded PID* on the same five channels: an altitude loop sets a pitch command allocated to elevator and symmetric flap and twist, symmetric twist regulates speed, lateral/heading guidance commands differential twist, and differential flap stabilizes roll; its 18 gains are tuned by random search and an evolution strategy. *Model predictive control* serves as a model-based reference: MPPI [16] minimizes $J = \sum_{i=0}^{H} \ell(x_{k+i}, p^{\star}_{k+i})$ over control sequences through the fast-CPG interface, with $K = 96$ sampled sequences of 1 s horizon, re-planned every 0.1 s on an exact, state-synchronized copy of the nominal simulator. A *nominal* variant assumes no wind; an *offset-free* variant estimates a constant wind online from velocity prediction errors. MPC thus has a perfect model up to wind, delay, servo and mass/aero errors, which isolates what learning contributes.

## VI. Preliminary Results

**H1: stabilization.** With the gait alone the robot pitches up and climbs out within 113 control steps (2.3 s) on all six references (Fig. 4a). The tuned PID controller fails the same way, only later (0 of 60 episodes in calm air and crosswind; median 126 steps): linear feedback on these coupled channels is not enough for this airframe. Residual policies trained with wind randomization fly every calm-air episode from perturbed starts with IQM errors of about 0.1 m and remain successful in gusts and $\pm 1\,\mathrm{m/s}$ crosswind with PPO, and with SAC except one finless seed under the gust. Policies trained in still air fail in constant crosswind: they lose heading, as the yaw divergence predicts, and leave the altitude band (Fig. 4a). On arcs the policy banks with differential twist (Fig. 4b) and reshapes the stroke several times per cycle (Fig. 5).

**H2: the fin.** With PPO (three seeds per arm, 180 episodes per condition), restoring the fin makes no measurable difference in calm air, gusts or crosswind (calm IQM difference $+0.012$ m, 95% CI $[-0.041, 0.061]$). Finned policies do deflect the rudder, but its yaw moment is 3.5–14 times smaller than that of differential twist in every run: given a rudder, the policy still steers with its wings. One deviation is open: finless SAC policies are less accurate under the gust (IQM 0.165 vs. 0.120 m), beyond the 20 % margin. Because the fin barely changes stability or damping, we attribute this provisionally to optimization rather than aerodynamics; Stage 2 tests this.

**H3: bandwidth.** The predicted ordering holds so far. Stroke-latched CPG policies ($B = 0$) are by far the least accurate (calm IQM 0.575 m, five seeds). CPG policies with $\tau = 0.1$ s ($B = 0.28$) are less accurate than residual policies, while with $\tau = 0.02$ s ($B = 0.75$) they reach residual accuracy in calm air (ten seeds each; geometric-mean IQM 0.110 vs. 0.136 m). The measured within-stroke range of the amplitude parameter, $21.9^\circ$ for $\tau = 0.02$ s against $8.0^\circ$ for $\tau = 0.1$ s, confirms that the faster filter is used to reshape strokes. Neither interface is equivalent to the other: the residual remains about 20 % more accurate in steady crosswind. Direct targets, with no gait.

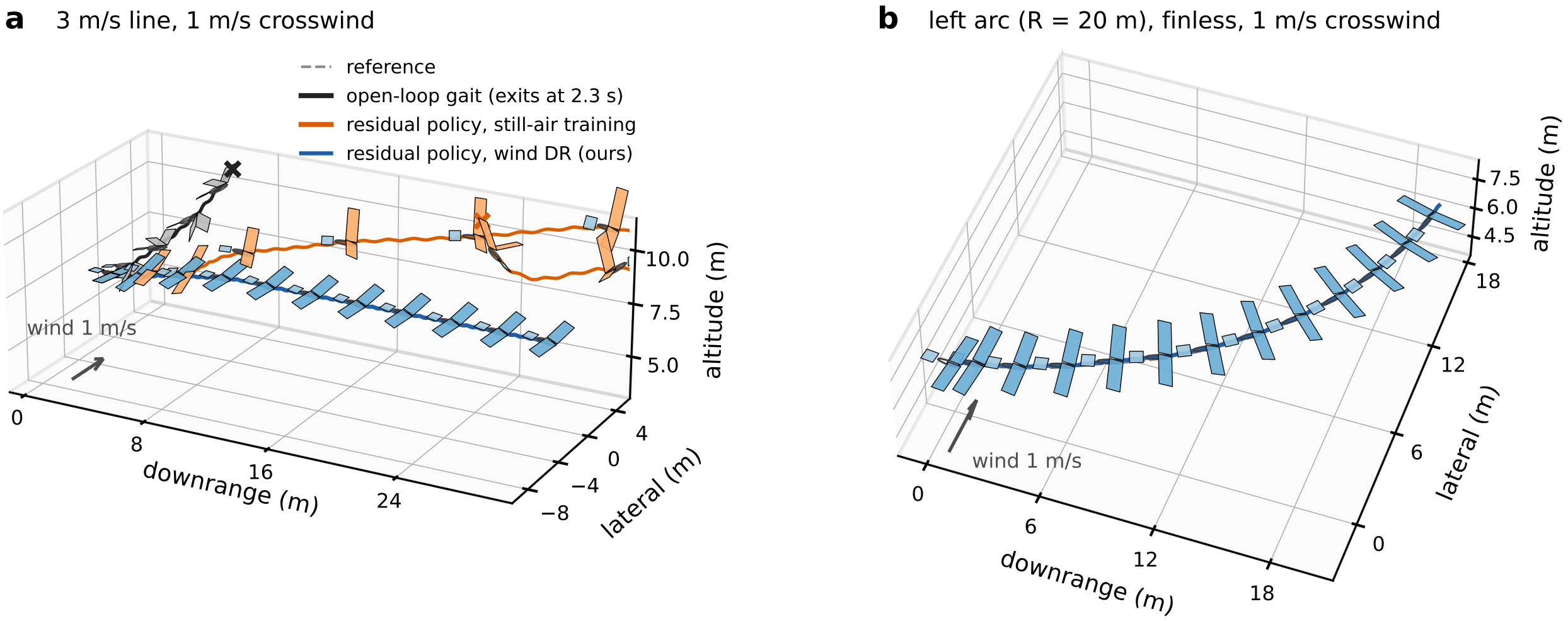

Fig. 4. Closed-loop flights of the finless vehicle in a constant 1 m/s crosswind (simulation; robot drawn at $2.5\times$ scale every 0.5 s to 1 s). (a) 3 m/s line: the open-loop gait pitches up and leaves the altitude band after 2.3 s ($\times$); a residual policy trained in still air drifts and climbs out; the residual policy trained with wind randomization tracks the reference. (b) The same policy on a 20 m-radius left arc, banking with differential wing twist.

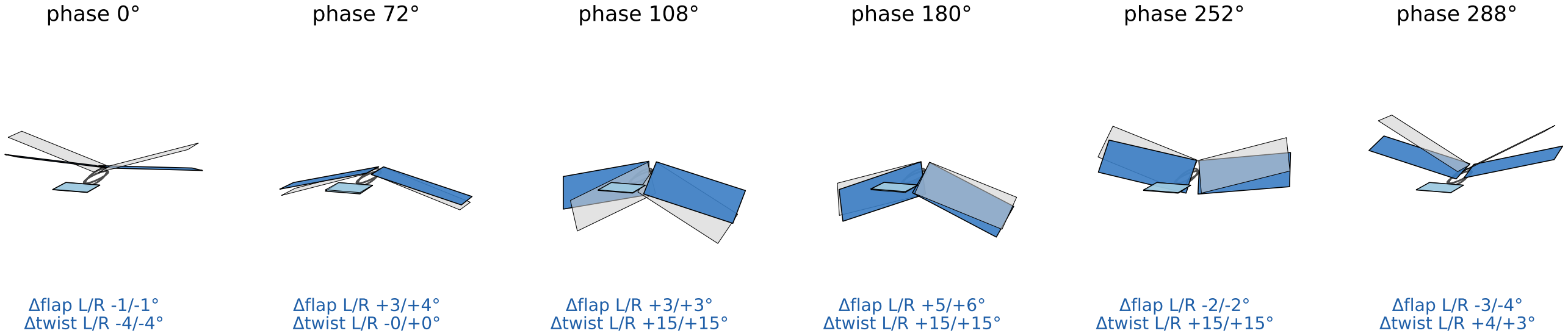

Fig. 5. One 0.2 s stroke during the arc of Fig. 4b, viewed from front-left with the body frame fixed. Gray: gait at the same phase; blue: gait plus residual (Eq. (3)); values: residual flap and twist per wing. The policy changes the stroke several times within one cycle, which an interface with low within-stroke bandwidth cannot do.

**H4: phase.** Without delay in training, 20 ms of policy-side delay ($\Delta\varphi = 36^\circ$) breaks every residual and direct-target policy, while filtered CPG policies are unaffected—the first half of **H4**. With issued-action observation, delay-randomized clock residuals succeed in 0.93/0.50 of episodes at 20/40 ms, against 0.05/0.00 when the applied action is observed. Fast-CPG policies trained with delay and servo randomization succeed in 1.00/0.99/0.94 of episodes at 20/40/60 ms and in 0.93 at $0.08\times$ servo rate (ten seeds), and lose little accuracy, whereas the same randomization multiplies the clock residual's calm-air error by about 2.7 relative to the fast CPG. Phase-absorbing interfaces thus pay less for timing robustness.

**Model-based reference.** On identical test episodes, the offset-free MPC is the most accurate controller in steady crosswind (IQM 0.18 m at 1 m/s, against 0.28 m for the $\pm 15^\circ$ residual), and the nominal MPC matches the policies in calm air and gusts. Under 40 ms actuator delay, $0.08\times$ servo rate, or mass or lift errors of 20 %, the offset-free MPC completes no episode: its wind estimate absorbs the unmodeled dynamics and drifts. It also needs about 2.5 s of computation per 20 ms step, more than three orders of magnitude more than a policy.

## VII. Insights and Stage-2 Plan

**Design principle.** The stroke-phase analysis yields a design rule for periodic, unstable flyers: match the within-stroke bandwidth of the interface to the actuation latency. Joint-level residuals give the highest accuracy because only joint-level commands can place corrections within a stroke; with issued-action observation and a phase-rate channel, the same joint-level commands remain effective when they arrive late. Joint-level control therefore needs neither a slow oscillator nor a hand-designed stabilizer: the gait supplies lift and thrust, and the policy supplies stroke-resolved corrections at each step.

**Stage 2.** Stage 2 completes the study at full scale: (i) ten seeds for every arm of **H2–H3**, centered on delay-aware joint-level residuals with a phase-rate channel; (ii) aerodynamic-coefficient randomization, extending the delay and servo randomization to the airframe; (iii) a disturbance-estimating MPC baseline; (iv) evaluation of both PPO and SAC at ten seeds; and (v) the complete related work. Because the policy outputs servo targets at 50 Hz, it runs on the robot's servo controller without modification, and experiments on the vehicle directly.

**Summary.** Residual actuator-target RL commands the wing joints within every stroke on top of a lift-producing gait. It stabilizes forward flight where open-loop and PID control fail, is the most accurate learned interface under steady crosswind, and stays effective under actuation delay.